\documentclass[letterpaper, 10pt, conference]{ieeeconf}  

\IEEEoverridecommandlockouts                              
\usepackage{xspace}
\usepackage{amssymb,paralist,epsfig,standalone,bm,placeins}  
\usepackage{graphicx} 
\usepackage{multirow}
\usepackage{makecell}
\usepackage{subcaption}
\usepackage{adjustbox}
\usepackage{multicol}
\usepackage[utf8]{inputenc}

\usepackage{amsmath,amsfonts,booktabs,cite} 
\usepackage{siunitx,textcomp} 
\usepackage{xcolor}              
\usepackage[hidelinks]{hyperref} 
\makeatletter
\newcommand*{\addFileDependency}[1]{%
  \typeout{(#1)}%
  \@addtofilelist{#1}%
  \IfFileExists{#1}{}{\typeout{No file #1.}}%
}
\makeatother

\newcommand{\figref}[1]{\hyperref[#1]{Fig.~\ref*{#1}}}
\newcommand{\tabref}[1]{\hyperref[#1]{Table~\ref*{#1}}}
\newcommand{\secref}[1]{\hyperref[#1]{Section~\ref*{#1}}}
\newcommand{\algoref}[1]{\hyperref[#1]{Algorithm~\ref*{#1}}}

\newcommand{\Nfull}{400}       
\newcommand{\Nedge}{76}        

\newcommand{\ours}{\textit{FlowCloth}}

\newcommand{\eg}{\textit{e.g.,}\xspace}
\newcommand{\ie}{\textit{i.e.,}\xspace}

\renewcommand{\Nfull}{441}
\renewcommand{\Nedge}{80}
\renewcommand{\ours}{\textsc{FlowCloth}}
\newcommand{\oursbase}{\ours{}-Base}   

\title{\LARGE \bf
FlowCloth: Real-Time Cloth State Estimation for \\ Robotic Manipulation via Conditional Flow Matching
}

\author{
Carlos Jiménez-Farfán$^{1,2,3}$, Irene Garcia-Camacho$^{1}$, Jay Kamat$^{1}$ and Júlia Borràs$^{1}$\\
\thanks{This work has been submitted to the IEEE for possible publication. Copyright may be transferred without notice, after which this version may no longer be accessible.}%
\thanks{This work is partially supported by project CHLOE-MAP PID2023-152259OB-I00 funded by MCIN/ AEI /10.13039/501100011033 and by ERDF, UE; by EU project ROMANDIC(HORIZON-WIDERA-2023-ACCESS-02-01-101159522); and by the EU under project FlexCycle (HORIZON-CL4-2024-DIGITAL-EMERGING-01-101189600).}
\thanks{$^{1}$ Institut de Robòtica i Informàtica Industrial, CSIC-UPC, Barcelona, Spain $^{2}$ TU Darmstadt, Germany $^{3}$ hessian.AI, Germany}
\thanks{This work was done during an internship of C.~Jiménez-Farfán at IRI.}
\thanks{\raggedright Corresponding author: \mbox{\tt\scriptsize igarcia@iri.upc.edu}}
}

\makeatletter
\let\@oldmaketitle\@maketitle
\renewcommand{\@maketitle}{\@oldmaketitle
  \begin{center}
    \includegraphics[width=\textwidth]{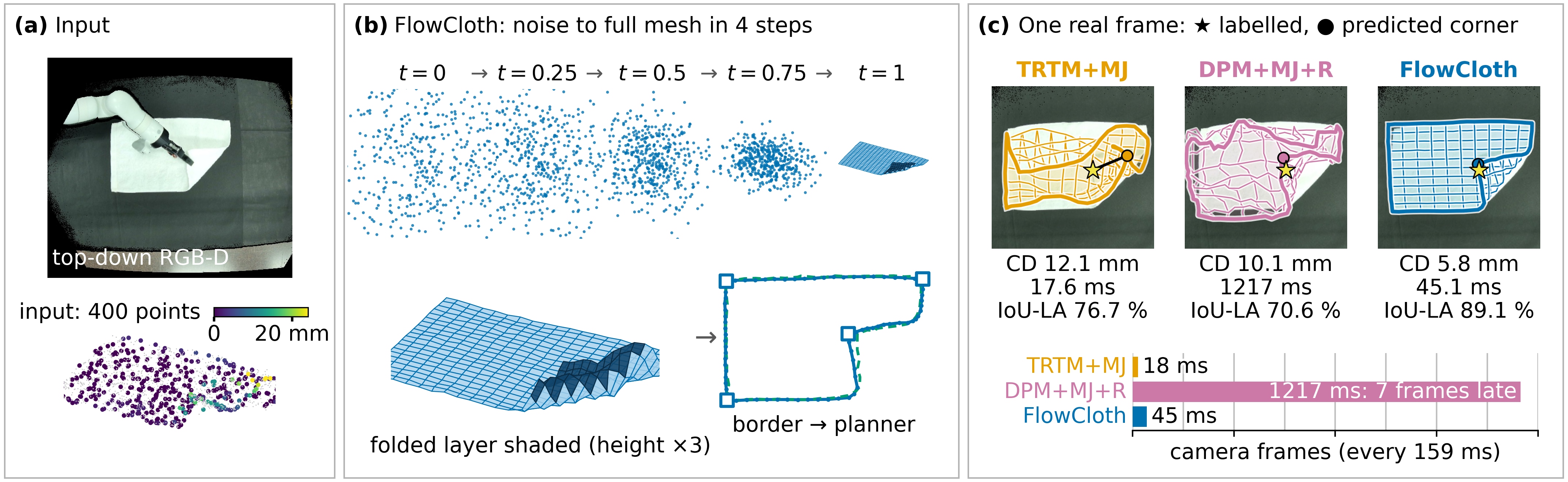}   
    \captionof{figure}{\small\textbf{\ours{} estimates the full cloth mesh, including the layers hidden under a fold, within one camera frame.} \textbf{(a)} Top-down RGB-D camera and the input point cloud (400 points; colour: depth above the table). \textbf{(b)} Four Euler steps transport Gaussian noise to the 441-node mesh; the folded-under layer is shaded. The mesh border and corners go to the folding planner; dashed: border of the contour-only variant. \textbf{(c)} \ours{} and baselines, all trained with the same simulated folds, on the same real frame, with the labelled (star) and predicted (dot) folded corner, and averages over 40 real rollouts: Chamfer distance, inference time against the camera period (159~ms), and latency-aware IoU.}

    \label{fig:hero}
  \end{center}
  \vspace{-2mm}}
\makeatother

\begin{document}
\maketitle
\addtocounter{figure}{-1}

\begin{abstract}
Closed-loop cloth manipulation needs the full 3D state of the cloth, including its self-occluded layers, from a single depth view at camera rate.
Diffusion-based estimators can represent this ambiguity, but their iterative sampling is too slow for control.
We present \ours{}, a 4-step conditional flow-matching estimator that predicts the full cloth mesh from a partial point cloud.
On the test set of the TRTM dataset, with the same architecture and data, it is more accurate than its diffusion counterpart and 25$\times$ faster.
This dataset targets crumpled cloth. We complement it with 11k simulated table-top folds, which lower the folded-corner error of \ours{} and of the TRTM GNN by more than 10$\times$.
In real-cloth experiments, training on fold data alone causes false fold estimations on flat cloth, which we resolve with an observation relief and a size-aware template.
On 40 real folding rollouts, \ours{} fits the observed cloth with a CD of 5.8~mm, against 12.1~mm for TRTM with the same folds and about 10~mm for diffusion, at 12.7~FPS on a consumer GPU.
A 1-step contour-only variant of \ours{} runs at 23~FPS and, with a fold planner, grasped a corner in all 10 robot trials and reached the goal in 8. Project page: \url{https://flow-cloth.github.io/}
\end{abstract}

\section{Introduction}
\label{sec:intro}
Cloth manipulation is central to robotic applications from household assistance (\eg laundry folding, dressing) to industrial textile handling~\cite{longhini2025unfolding}.
Cloth has a high-dimensional configuration space and occludes itself~\cite{zhu2022challenges}.
To act in closed loop, a robot must estimate the full 3D state of the cloth from a depth camera, at the rate at which the cloth changes.
A single view shows only the top layer, so the estimator has to infer the layers that a fold hides.

Generative diffusion models~\cite{ho2020ddpm,song2019score} can represent several plausible configurations for one observation.
UniClothDiff~\cite{tian2025uniclothdiff} applies them to cloth with a transformer denoiser that estimates the full mesh from a point cloud and a canonical template.
Its sampler, however, needs many sequential network evaluations. For instance, with 100 denoising steps, one frame takes 0.76~s on an NVIDIA L40S---several frame periods of the camera. 

Speed is not the only requirement. Estimators are trained in simulation, and the training data decides which states they can reconstruct. The TRTM dataset~\cite{wang2024trtm} targets crumpled cloth, where self-occlusion is severe, and contains few of the flat and folded table-top states that a folding robot produces.
An estimator trained on it alone misses these folds, and one that has learned folds in simulation can predict them on real cloth that lies flat.

We propose \ours{}, a flow-matching estimator for real-time cloth state estimation (Fig.~\ref{fig:hero}), and study what it needs to work on a real folding task. Our contributions are:

\begin{enumerate}
    \item \ours{}, a flow-matching estimator that predicts the full cloth mesh in four Euler steps, trained with an endpoint loss that weights the times a few-step sampler uses. With the same architecture and data, it is more accurate than its diffusion counterpart at a 25$\times$ lower latency.
    \item A set of 11k simulated table-top fold states that complements the TRTM dataset~\cite{wang2024trtm}. Fine-tuning on it lowers the folded-corner error of both \ours{} and TRTM by more than $10\times$.
    \item Deployment-consistent training with an observation relief and a size-aware template, which remove the false folds that simulated fold data causes on real flat cloth.
    \item A real-world evaluation on 40 rollouts of a folding task with four cloths, where \ours{} fits the observed cloth more closely than both baselines in real time.
\end{enumerate}


\section{Related Work}
\label{sec:related_work}

\paragraph*{\textbf{Cloth state estimation}}
Many cloth manipulation systems avoid explicit state estimation and learn action primitives from images~\cite{ha2022flingbot,avigal2022speedfolding}.
Explicit estimators recover the vertices of a mesh, including its occluded parts, which gives planners a full geometric state~\cite{longhini2025unfolding}.
TRTM~\cite{wang2024trtm}, our regression baseline, regresses the vertices of a template mesh from one depth image with a convolutional encoder and a graph neural network (GNN).
MEDOR~\cite{huang2022medor} refines a single-view mesh estimate at test time, GarmentNets~\cite{garmentnets} and GarmentTracking~\cite{xue2023garmenttracking} work in a canonical space from multi-view or sequential point clouds, and Cloth-Splatting~\cite{longhini2024clothsplatting} uses differentiable rendering, which is not fast enough for closed-loop control.
These estimators are trained mainly in simulation, and the gap between cloth simulators and real cloth has been measured~\cite{blancomulero2024sim2real}.
We show that the coverage of the simulated data matters as well, and complement the TRTM dataset with the folded states of a folding task.

\paragraph*{\textbf{Generative state estimation}}
Under self-occlusion, several states explain the same observation, and a regressor trained with a squared loss predicts their average.
Generative models represent the distribution instead, for example in human mesh recovery~\cite{kolotouros2021prohmr}, object pose estimation~\cite{zhang2023genpose} and point-cloud completion~\cite{lyu2022pdr}.
For cloth, UniClothDiff~\cite{tian2025uniclothdiff} trains a transformer denoiser conditioned on a mesh template and a point cloud, and RaggeDi~\cite{ye2024raggedi} predicts point-wise translations with an image diffusion model.
Concurrently with our work, ClothAtlas~\cite{lundell2026clothatlas} identifies a garment among a library of canonical meshes and estimates its configuration with graph-conditioned flow matching and 30 integration steps, and ClothCode~\cite{ru2026clothcode} estimates garment states with masked generative transformers.
Our work is complementary, since \ours{} targets real-time estimation of a known cloth with four steps, and studies the training data and the deployment conditions under which such an estimator works on a real folding task.

\paragraph*{\textbf{Efficiency in generative models}}
The cost of a diffusion model lies in its sequential sampler.
Training-free samplers such as DDIM~\cite{song2021ddim} reduce the number of steps, but at the 11~ms per network evaluation of this architecture on our robot workstation, even 20 steps take longer than the frame period of our recordings.
Distillation reduces the sampler to a few steps or one~\cite{song2023consistency}, as Consistency Policy~\cite{prasad2024consistencypolicy} does for Diffusion Policy~\cite{chi2023diffusion}.
Flow matching~\cite{lipman2023flow} and rectified flow~\cite{liu2023rectifiedflow} instead train on straight noise-to-data paths, whose learned field can be integrated in few steps, and have been adopted for robot action generation~\cite{black2024pi0}.
Where such a sampler is accurate depends on how the loss is weighted over time~\cite{kingma2023understanding,esser2024sd3}.
\ours{} is trained once, without distillation, with a loss that weights the times at which its four-step sampler evaluates the network.


\section{FlowCloth}
\label{ssec:flowcloth}
\ours{} builds upon UniClothDiff~\cite{tian2025uniclothdiff}, specifically its diffusion perception model (DPM), and introduces a conditional flow-matching objective and sampler.

\subsection{Problem and Flow Matching}
\label{ssec:fm}
Consider the mesh representation of the cloth, with $N$ vertices on a regular grid.
At each time step, a depth camera yields a point cloud $\mathcal{P} \in \mathbb{R}^{M \times 3}$, a noisy and partial view of the cloth surface.
Given $\mathcal{P}$ and a flat template $\mathbf{q}_{\mathrm{tmpl}} \in \mathbb{R}^{N \times 3}$, the task is to estimate the vertex positions $\mathbf{q} \in \mathbb{R}^{N \times 3}$.

Flow matching~\cite{lipman2023flow, liu2023rectifiedflow} learns a velocity field $v_\theta(\mathbf{x}, t, \mathbf{c})$, $t \in [0,1]$, whose ordinary differential equation $d\mathbf{x}_t/dt = v_\theta(\mathbf{x}_t, t, \mathbf{c})$ transports noise $\mathbf{x}_0 \sim \mathcal{N}(\mathbf{0}, \mathbf{I})$ to data $\mathbf{x}_1$, given a conditioning signal $\mathbf{c}$.
We use the linear path of rectified flow~\cite{liu2023rectifiedflow},
\begin{equation}
    \mathbf{x}_t \;=\; (1 - t)\,\mathbf{x}_0 \;+\; t\,\mathbf{x}_1,
    \label{eq:interpolant_prelim}
\end{equation}
whose velocity is the constant $\mathbf{v} = \mathbf{x}_1 - \mathbf{x}_0$.
The network regresses $\mathbf{v}$ at times $t \sim \mathcal{U}[0,1]$, and samples are drawn with $K$ Euler steps,
\begin{equation}
    \mathbf{x}_{t+\Delta t} \;=\;
    \mathbf{x}_t \;+\; \Delta t \cdot v_\theta(\mathbf{x}_t,\, t,\, \mathbf{c}),
    \quad \Delta t = \tfrac{1}{K}.
    \label{eq:euler_prelim}
\end{equation}
The regression is minimised by the average velocity of all paths through $\mathbf{x}_t$, so the learned field is in general curved.
The more the conditioning determines $\mathbf{x}_1$, the straighter the field and the fewer steps are needed.
With $K=1$ the sampler returns the conditional mean $\mathbb{E}[\mathbf{x}_1 \mid \mathbf{c}]$ and thus the best estimate in the mean-squared sense, but an average over the plausible configurations.

\subsection{Architecture and Training Objective}
\label{ssec:objective}
The data endpoint is the cloth mesh, $\mathbf{x}_1 = \mathbf{q}$, and the conditioning is $\mathbf{c} = (\mathbf{q}_{\mathrm{tmpl}}, \mathcal{P})$.
As in UniClothDiff, the template is concatenated channel-wise to the current state, and the point cloud enters through cross-attention.
The mesh is tokenised into 64 patches of 16 vertices, and the point cloud into local patches by farthest point sampling and nearest-neighbour grouping~\cite{qi2017pointnetpp}. We use a 6-layer transformer~\cite{vaswani2017attention} backbone with adaptive layer normalisation~\cite{peebles2023dit}.
With $\hat{\mathbf{v}}$ the network output, the velocity loss is
\begin{equation}
    \mathcal{L}_{\mathrm{vel}} \;=\;
    \mathbb{E}_{t,\,\mathbf{x}_0,\,\mathbf{x}_1}\,
    \frac{1}{N} \sum_{i=1}^{N} \bigl\| \hat{\mathbf{v}}_i - \mathbf{v}_i \bigr\|^2.
    \label{eq:loss_vel}
\end{equation}

\paragraph*{\textbf{Endpoint loss as a time weighting}}
On the path~\eqref{eq:interpolant_prelim}, a velocity estimate at time $t$ implies an estimate of the endpoint,
\begin{equation}
    \hat{\mathbf{x}}_1 \;=\; \mathbf{x}_t \;+\; (1 - t)\,\hat{\mathbf{v}},
    \label{eq:x1hat}
\end{equation}
at no extra cost.
A $K$-step Euler sampler evaluates the network only at $t = 0, \tfrac{1}{K}, \dots, 1-\tfrac{1}{K}$, and its output is this endpoint estimate at the last of these times.
We therefore also penalise the endpoint error:
\begin{equation}
    \mathcal{L}_{\mathrm{shape}} \;=\;
    \mathbb{E}_{t,\,\mathbf{x}_0,\,\mathbf{x}_1}\,
    \frac{1}{N} \sum_{i=1}^{N} \bigl\| \hat{\mathbf{x}}_{1,i} - \mathbf{x}_{1,i} \bigr\|^2.
    \label{eq:loss_shape}
\end{equation}
Since $\hat{\mathbf{x}}_1 - \mathbf{x}_1 = (1-t)(\hat{\mathbf{v}} - \mathbf{v})$, this is not a separate objective but a time weighting of the velocity regression, in which $\mathcal{L}_{\mathrm{vel}} + \lambda_{\mathrm{sw}}\,\mathcal{L}_{\mathrm{shape}}$ weights time $t$ by
\begin{equation}
    w(t) \;=\; 1 + \lambda_{\mathrm{sw}}\,(1-t)^2 .
    \label{eq:time_weight}
\end{equation}
The minimiser is unchanged.
The weighting moves the capacity of the model towards small $t$, where a velocity error is extrapolated over the longest remaining interval and where a few-step sampler places its evaluations.
Such weightings are a common design choice for diffusion and flow models~\cite{kingma2023understanding,esser2024sd3}.

\paragraph*{\textbf{Corner weighting}}
In folding, the cloth corners are the grasp targets~\cite{borras2020grasping}.
The four corners $\mathcal{K}$ are less than $1\%$ of the vertices, so they have little influence on a loss that averages over all vertices.
We add
\begin{equation}
    \mathcal{L}_{\mathrm{corner}} \;=\; \mathbb{E}_{t,\,\mathbf{x}_0,\,\mathbf{x}_1}\, \frac{1}{|\mathcal{K}|} \sum_{k \in \mathcal{K}} \bigl\| \hat{\mathbf{x}}_{1, k} \;-\; \mathbf{x}_{1, k} \bigr\|^2
    \label{eq:loss_corner}
\end{equation}
and train with
\begin{equation}
    \mathcal{L} \;=\;
    \mathcal{L}_{\mathrm{vel}}
    \;+\; \lambda_{\mathrm{sw}}\,\mathcal{L}_{\mathrm{shape}}
    \;+\; \lambda_{\mathrm{corner}}\,\mathcal{L}_{\mathrm{corner}},
    \label{eq:loss_total}
\end{equation}
with $\lambda_{\mathrm{sw}} = 100$ and $\lambda_{\mathrm{corner}} = 2.5$ for all models, set empirically from preliminary experiments.

\subsection{Deployment-consistent Training}
\label{ssec:training}
We train on the TRTM dataset~\cite{wang2024trtm}. It pairs each depth view with its full cloth mesh, including its self-occluded layers, which is the state a generative model must recover. 
Four choices align training with what the estimator sees on the robot.

\paragraph*{\textbf{Observation-based normalisation (N)}}
Normalising a training sample with its ground-truth mesh uses information that is not available at deployment.
Instead, we normalise with the observed point cloud, which is centred at its centroid and scaled to unit maximum radius, and express the mesh and the template in the same frame.
In training, we jitter the scale by $\pm10\%$.

\paragraph*{\textbf{MuJoCo simulated folds (MJ)}}
The TRTM dataset was built for crumpled cloth, where self-occlusion is severe, and its training data is dominated by such states. About 82\% of the samples have no corner folded onto the cloth, and almost none lie flat.
To cover the states of a folding task, we use 11{,}106 settled table-top states simulated in MuJoCo~\cite{todorov2012mujoco}, which among open-source simulators follows real cloth most closely in dynamic manipulation~\cite{blancomulero2024sim2real}.
They are rectangular cloths (longest side 460--530~mm, aspect ratio 0.8--1) with randomised thickness, bending stiffness, friction and crease sharpness. The set contains corner folds (35\%), folds parallel to an edge (31\%), double folds (16\%), imperfect folds such as a slipped or partly undone fold (10\%), and flat or wrinkled cloth (8\%).
The set is split by simulation episode into 9{,}985 training, 569 validation and 552 test samples.

\paragraph*{\textbf{Observation relief (R)}}
The depth image of a real cloth is not smooth. It can show a raised hem, storage creases and sensor noise.
A model that has learned folds from clean simulated depth can read this relief as the edge of a fold.
We therefore add an imitation of it to the observation of every training sample.

\paragraph*{\textbf{Size-aware template (T)}}
A template of unit size encodes the topology of the cloth but not its extent, so a flat cloth and a larger cloth with a strip folded under produce the same input.
We express the template in the frame of the observation, a rectangle with the two side lengths of the cloth, divided by the normalisation scale of the observed point cloud.
In training, the side lengths are those of the ground-truth cloth with a jitter of $\pm5\%$, and with probability 0.75 one axis of the cloth and of the template is scaled by a factor in $[0.6, 1]$, so that the model sees rectangular cloths.
On the robot, the two sides are measured automatically once from the outline of the flat cloth in the camera image.

\paragraph*{\textbf{Models}}
\oursbase{} is trained on the TRTM training split with N.
\ours{} is \oursbase{} fine-tuned for 100k steps on 30\% MuJoCo and 70\% TRTM samples, with R and T.
To show the effect of each component, we also report two intermediate fine-tunes of \oursbase{}, one with the MuJoCo folds only (+MJ) and one with the MuJoCo folds and the relief (+MJ+R). In this notation, \ours{} is +MJ+R+T.


\section{Experiments}
\label{sec:experiments}
We designed the experiments to answer four questions:
\begin{itemize}
    \item\textbf{Q1.} Is flow matching as accurate as diffusion and regression, and at what cost?
    \item\textbf{Q2.} Can estimators trained on the TRTM dataset reconstruct table-top folds, and does our simulated fold set close the gap?
    \item\textbf{Q3.} What does the estimator need to transfer to real cloth, and how does it compare with the baselines there?
    \item\textbf{Q4.} Is \ours{} fast and stable enough for closed-loop use?
\end{itemize}

\subsection{Simulation Data and Metrics}
We use the synthetic part of the TRTM dataset~\cite{wang2024trtm}, with a $21\!\times\!21$ mesh ($N = \Nfull$) and its official split of 84{,}026 training, 23{,}936 validation and 12{,}039 test frames.
As in TRTM, the point cloud is back-projected from the depth image and subsampled to $M$ points.
Training samples are augmented with a random rotation about the vertical axis, a translation of up to 5\% of the observation radius and Gaussian point jitter ($\sigma = 0.002$).

Errors on the TRTM test set are computed after normalising both meshes with the ground-truth mesh, and are reported in \% of the cloth radius $r$. We report the vertex MSE ($\times10^{-2}$, in $r^2$), the Chamfer-L1 distance (CD), the mean error of the four corners and the Hausdorff distance, the largest distance from a vertex to the nearest vertex of the other mesh.
Folds are evaluated on the MuJoCo test set by how well the \emph{folded corners} are located. A corner is folded if the fold has turned it over, so that it lies face-down on the cloth in the ground truth. For each folded corner we measure the distance in the table plane between its predicted and its true position (star and dot in Fig.~\ref{fig:hero}c), and report the median, the share within 30~mm and the 90th percentile, for generative models over four noise draws per sample.
Latency is measured per frame on an NVIDIA L40S.

\subsection{Baselines}
\textbf{TRTM}~\cite{wang2024trtm} regresses the vertex positions with a GNN from the depth image. We use the authors' released checkpoint and evaluate it on the same clean depth images as the other methods.
For \textbf{TRTM+MJ} we fine-tune this checkpoint with 30\% MuJoCo samples, following our protocol (Sec.~\ref{ssec:training}).
\textbf{DPM} is the diffusion perception model of UniClothDiff~\cite{tian2025uniclothdiff}. We retrain it on the same data with the same architecture, normalisation and point clouds as \oursbase{}, with its native schedule (1M steps, $\epsilon$-prediction), and sample it with 100 DDPM steps.
\textbf{DPM+MJ+R} is its fine-tune with the MuJoCo folds and the relief.

\subsection{Implementation}
All models are trained on one NVIDIA L40S.
\ours{} and DPM share the transformer and the integer timestep conditioning with $T=1000$, so they differ only in the generative formulation.
\oursbase{} is trained with AdamW (weight decay $0.01$), a learning rate of $10^{-4}$ with 3{,}000 warm-up steps and cosine decay, a batch size of 32 and bf16 mixed precision, for at most 600k steps (${\sim}1.3$ days).
Its checkpoint is selected every 10k steps by the corner error plus $1.5\times$ the CD on 1{,}000 validation frames.
The fine-tunes run for 100k steps with a learning rate of $5\cdot10^{-5}$ and select the checkpoint every 5k steps on 500 validation samples of their data mix.
Unless stated otherwise, \ours{} is sampled with four Euler steps.

\subsection{Real-World Experiments}
\label{ssec:real_world}
\begin{figure}
\centering
\begin{subfigure}{\linewidth}
    \centering
    \includegraphics[width=\linewidth]{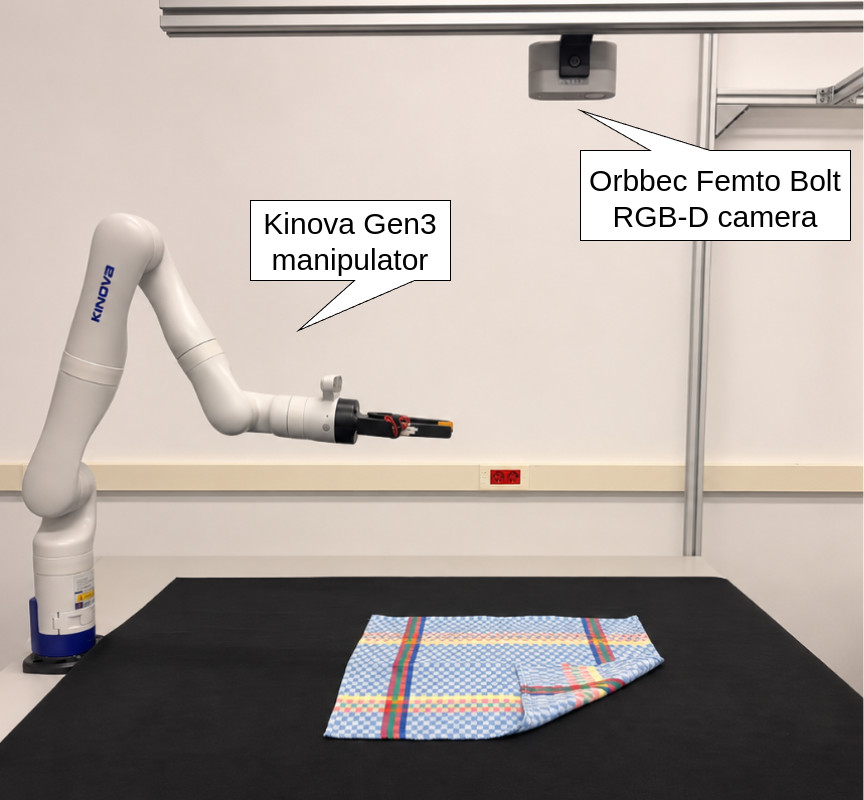}
    \caption{Real-world setup with a Kinova Gen3 and a top-down Orbbec Femto Bolt RGB-D camera.}
    \label{fig:robot_setup}
\end{subfigure}
\hfill
\vspace{5pt}
\begin{subfigure}{\linewidth}
   \centering
    \includegraphics[width=\linewidth]{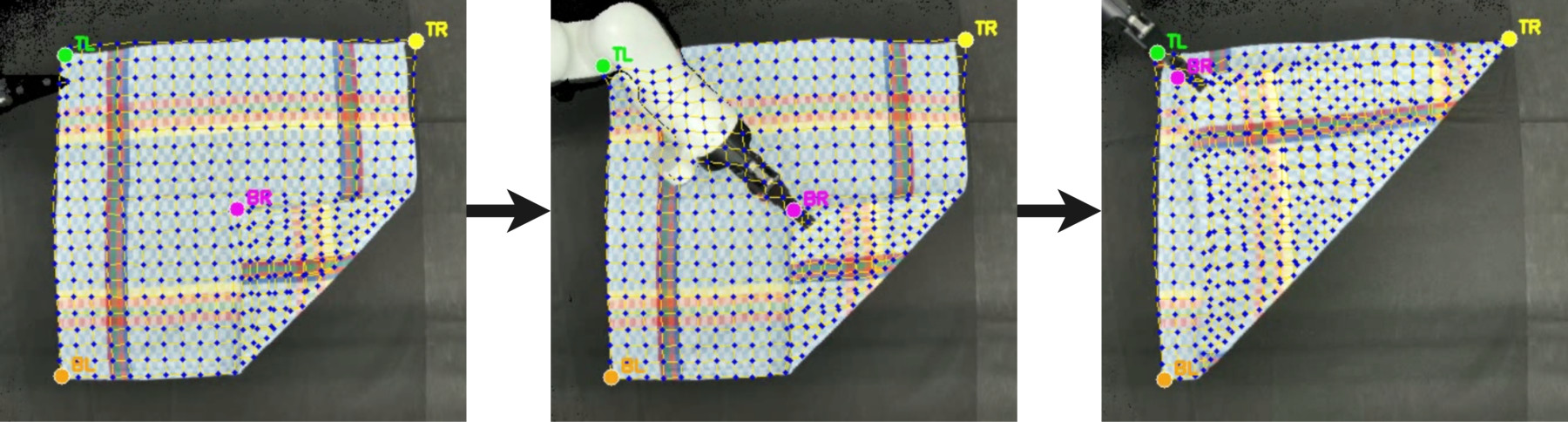}
    \caption{Folding sequence of a real-world trial: top view of the RGB image with the predicted mesh and corners overlaid.} 
    \label{fig:folding_sequence}
\end{subfigure}
\caption{Real-world experiments.}
\label{fig:figures}
\end{figure}
A Kinova Gen3 manipulator performs a folding task under a top-down Orbbec Femto Bolt~\cite{orbbec2024femto} RGB-D camera (Fig.~\ref{fig:robot_setup}).
The cloth is segmented by colour and back-projected into a point cloud, and points far from the fitted table plane, such as the robotic arm or a human hand, are removed.
We recorded 40 rollouts with 9{,}651 frames of four cloths of different size and texture (two towels, a napkin and a plaid cloth).
In 26 rollouts the robot folds the cloth (corner, diagonal, half and edge-parallel folds; Fig.~\ref{fig:folding_sequence}), in 12 a human folds it by hand through several states, and 2 show only the flat cloth.
During the recordings, an earlier variant of \ours{} estimated the state online.
When the robot folded, the grasp point was one of the four corners of this online estimate.
All tracking results are offline replays, in which every frame is preprocessed once and all methods receive identical inputs, TRTM as a masked depth image.
A generative estimator jitters because each frame starts from new noise and because small input changes alter the conditioning.
Besides this \emph{default setting}, we therefore report a \emph{deployed setting} that fixes the initial noise and stabilises the input. For the latter, the table plane is locked after 30 frames, the normalisation is smoothed over time and the point subsample is kept stable. The baselines receive the same input stabilisation. With a \emph{warm start}, each frame starts from the previous estimate instead of from noise.

\begin{figure}[htb!]
    \centering
    \includegraphics[width=\linewidth]{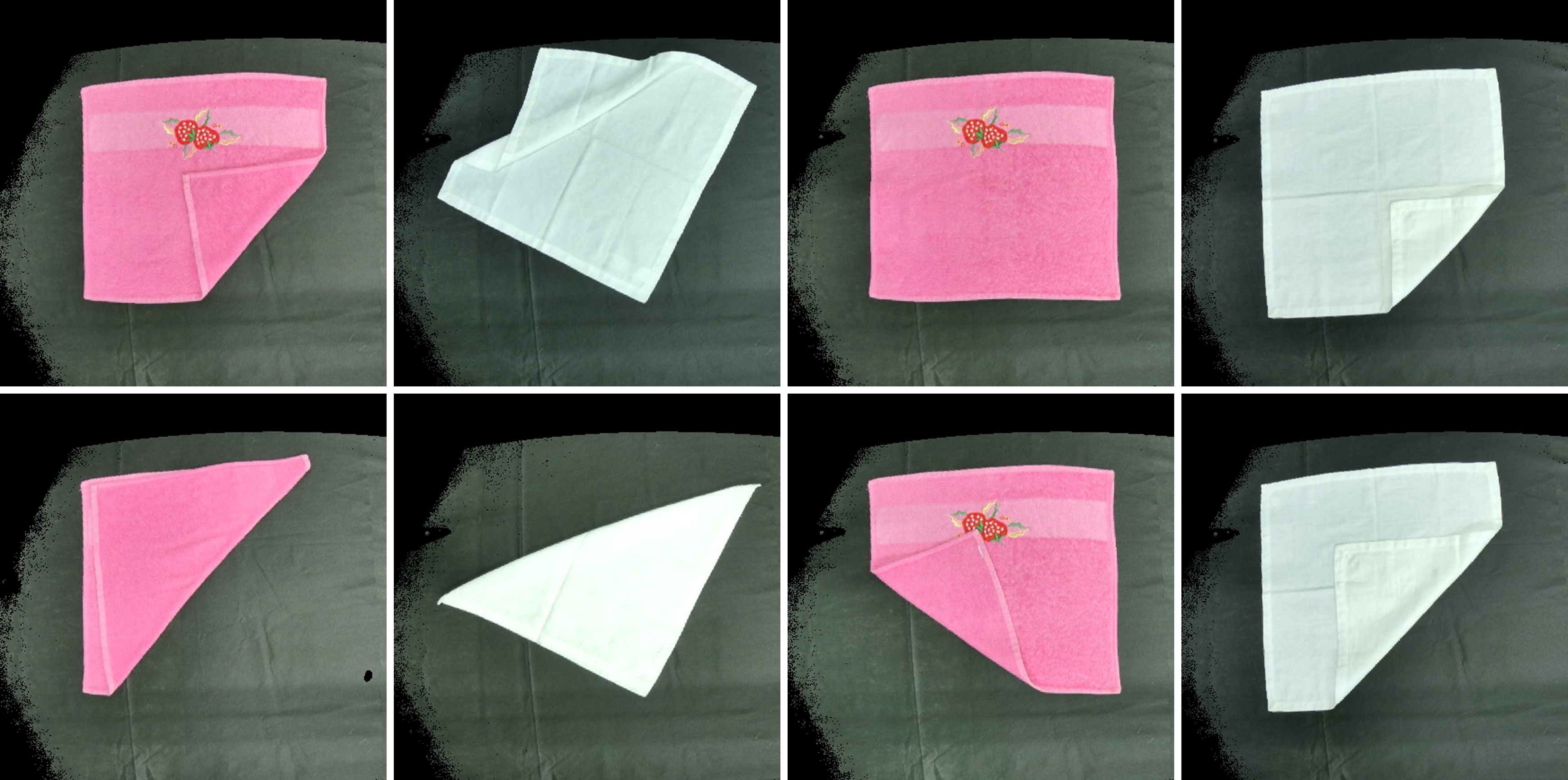}
    \caption{The four goals of the planner trials, from left to right: diagonal, diagonal rotated, single corner and deeper corner fold. Top: start configuration; bottom: goal configuration. The cloth is shown in the goal configuration first and then placed in the start configuration, from which the robot folds it with one pick-and-place motion. Pink towel and white napkin.}
    \label{fig:planner_goals}
\end{figure}

To test the estimate in the loop, we recorded 20 further trials in which the robot folds towards a given goal using the plan of CloSE~\cite{kamat2026close} (Sec.~\ref{ssec:close}).
We use three of the cloths (napkin, $490{\times}490$~mm; pink towel, $460{\times}500$~mm; plaid cloth, $510{\times}530$~mm).
Each trial has one of four goals (Fig.~\ref{fig:planner_goals}).
In the \emph{diagonal} goal, a corner that is folded onto the cloth is carried to the opposite corner, which folds the cloth along its diagonal. \emph{Diagonal, rotated} is the same goal with the cloth rotated by about $25^\circ$ on the table.
In the \emph{single corner} goal, one corner of the flat cloth is folded onto it, so that the flap covers about 20\% of the cloth, and in the \emph{deeper corner fold} a corner that is already folded (flap of about 13\%) is folded further, to about 30\%.
The cloth is first captured in the goal configuration and then placed in its start configuration, which is the flat cloth for the single corner goal and the cloth with one corner folded onto it for the other three.
The planner receives the contour and the corners of the online estimate and plans the pick and place points, and the robot executes one pick-and-place motion.
Half of the trials use \ours{}, the other half \ours{}-C (contour), a variant that predicts only the \Nedge{} boundary nodes.

\paragraph*{\textbf{Metrics}}
Real captures have no ground-truth mesh, so predictions are compared with the observed cloth, excluding the parts hidden by the arm or a hand.
We report the symmetric CD (in mm) between the observed points and the predicted surface, the silhouette IoU, and the temporal jitter (mean node acceleration of the raw predictions, in mm/frame$^2$).
The inference time is measured on the robot workstation (RTX~3070~Ti).
A latency-aware (LA) replay follows the recorded timestamps, so that a prediction counts for a frame only if it is ready before the next frame arrives; otherwise the last finished prediction is scored. We report its IoU on the 2{,}959 frames in which the cloth moves.

Folds are evaluated on annotations that were set from the RGB frames before any model was scored.
In the 720 still frames with flat cloth (18 rollouts), we count \emph{false folds}, \ie frames with more than 10\% of the mesh area folded under.
In 30 still frames with a corner or diagonal fold, the folded corner is marked in the image, and we report its distance to the predicted corner.
For the seven edge-parallel folds shallower than a half, we report the share of still frames in which the flap is reconstructed on the correct side.
The size-aware template is measured once per cloth and session from the outline of the flat cloth.

Comparisons use two-sided paired Wilcoxon signed-rank tests over the 40 rollouts or the 30 labelled corners across seeds.
We report two success rates.
A grasp is successful if the gripper picks up a corner of the cloth. It depends on the estimate, because the grasp point is a corner of the estimated border.
A placement is scored on the silhouette. We compare the final silhouette of the cloth after the fold with its silhouette in the goal configuration, after a rigid alignment in the image (IoU), and count it as successful if the IoU is at least 0.9. The placement depends on the estimate, the planner and the execution of the motion.

\subsection{Fold Planning with CloSE}
\label{ssec:close}
We use the CloSE representation~\cite{kamat2026close} to plan folding actions. CloSE is a geometric, cloth shape-independent representation that captures the fold location from the dGLI coordinates~\cite{dGLIAMC, BorrasICRA23}. Given the current and the goal configuration of the cloth, we command the robot to fold the cloth towards the goal. In our trials, the goal is a diagonal fold or a single folded corner (Sec.~\ref{ssec:real_world}, Fig.~\ref{fig:planner_goals}). We first estimate the fold location using the cloth border as described in~\cite{kamat2026close}. Then, we compare the corners that are already folded with the desired corners to be folded. If no extra corners have been folded, we continue with folding to reach the desired goal configuration. However, if more corners than necessary are folded, we first unfold the cloth before proceeding with the folding action.

\section{Results}
\label{sec:results}


\begin{table}[t]
  \centering
  \footnotesize
  \caption{Results on the TRTM test set. Errors in \% of the cloth radius $r$ (MSE in $10^{-2}r^2$); ms: single-frame latency on an NVIDIA L40S. \textsc{FlowCloth} is \textsc{FlowCloth}-Base after the fine-tuning of Sec.~\ref{ssec:training}; the other models are trained on the TRTM data only. $\pm$ over 3 seeds. \textbf{Bold}: best of the models trained on the TRTM train set only.}
  \label{tab:main_test}
  \setlength{\tabcolsep}{3pt}
  \begin{adjustbox}{max width=\linewidth, max totalheight=0.84\textheight}
  \begin{tabular}{l c c c c c c}
    \toprule
    \textbf{Method} & \textbf{Steps} & \textbf{MSE}\,$\downarrow$ & \textbf{CD}\,$\downarrow$ & \textbf{Corner}\,$\downarrow$ & \textbf{Hausd.}\,$\downarrow$ & \textbf{ms}\,$\downarrow$ \\
    \midrule
    TRTM~\cite{wang2024trtm} & -- & $\mathbf{0.42}$ & $2.83$ & $\mathbf{7.75}$ & $9.91$ & 9.6 \\
    DPM~\cite{tian2025uniclothdiff} & 100 & $2.90 \pm 0.09$ & $5.76 \pm 0.20$ & $14.39 \pm 0.51$ & $24.03 \pm 0.70$ & 755.2 \\
    \midrule
    \textsc{FlowCloth}-Base & 1 & $0.67 \pm 0.01$ & $2.87 \pm 0.01$ & $8.44 \pm 0.02$ & $9.33 \pm 0.02$ & $\mathbf{7.5}$ \\
    \textsc{FlowCloth}-Base & 4 & $0.75 \pm 0.01$ & $\mathbf{2.46 \pm 0.01}$ & $7.79 \pm 0.06$ & $\mathbf{7.27 \pm 0.02}$ & 29.4 \\
    \textsc{FlowCloth}-Base & 10 & $0.82 \pm 0.03$ & $2.55 \pm 0.01$ & $8.44 \pm 0.14$ & $7.34 \pm 0.02$ & 73.0 \\
    \midrule
    \textsc{FlowCloth} (Fine-tuned) & 4 & $0.80 \pm 0.01$ & $2.56 \pm 0.01$ & $8.25 \pm 0.05$ & $7.44 \pm 0.01$ & 29.4 \\
    \bottomrule
  \end{tabular}
  \end{adjustbox}
\end{table}

\begin{table}[t]
  \centering
  \footnotesize
  \caption{Results on fold data. CD on the TRTM test set (\% of $r$) and horizontal error of the folded corners on the MuJoCo test set (mm). +MJ: fine-tuned with 30\% MuJoCo folds; R: observation relief; T: size-aware template. $\pm$ over 3 seeds (other rows: one model). Best in \textbf{bold}.}

  \label{tab:folds}
  \setlength{\tabcolsep}{3pt}
  \begin{adjustbox}{max width=\linewidth, max totalheight=0.84\textheight}
  \begin{tabular}{l c | c c c}
    \toprule
     & \textbf{TRTM test} & \multicolumn{3}{c}{\textbf{MuJoCo folds: folded corners}} \\
    \textbf{Method} & \textbf{CD}\,$\downarrow$ & \textbf{Median}\,$\downarrow$ & \textbf{$\leq$30\,mm (\%)}\,$\uparrow$ & \textbf{p90}\,$\downarrow$ \\
    \midrule
    TRTM~\cite{wang2024trtm} & $2.83$ & $127.1$ & $2$ & $226$ \\
    TRTM~\cite{wang2024trtm}+MJ & $2.88$ & $10.1$ & $77$ & $73$ \\
    \midrule
    DPM~\cite{tian2025uniclothdiff} & $5.76 \pm 0.20$ & $110.3 \pm 10.1$ & $4 \pm 1$ & $221 \pm 11$ \\
    DPM~\cite{tian2025uniclothdiff}+MJ+R & $5.87$ & $44.2$ & $27$ & $82$ \\
    \midrule
    \textsc{FlowCloth}-Base & $\mathbf{2.46 \pm 0.01}$ & $121.0 \pm 5.1$ & $5 \pm 1$ & $216 \pm 11$ \\
    \quad +MJ & $2.47$ & $\mathbf{8.7}$ & $\mathbf{94}$ & $\mathbf{23}$ \\
    \quad +MJ+R & $2.58$ & $11.7$ & $90$ & $30$ \\
    \quad +MJ+R+T (ours) & $2.56 \pm 0.01$ & $9.7 \pm 0.1$ & $\mathbf{94 \pm 0}$ & $24 \pm 0$ \\
    \midrule
    \ours{}-C (contour, 1 step) & -- & $12.9 \pm 0.4$ & $90 \pm 1$ & $30 \pm 1$ \\
    \bottomrule
  \end{tabular}
  \end{adjustbox}
\end{table}

\subsection{Q1: Flow Matching against Diffusion and Regression}
\label{ssec:sim_results}
\oursbase{}, trained on the same data as the baselines, is more accurate than diffusion on every metric and 25$\times$ faster. Against TRTM it reconstructs the surface better but not the individual vertices, and it is slower, though fast enough for real-time manipulation (\autoref{tab:main_test}).

\paragraph*{\textbf{Diffusion}}
DPM has more than $2\times$ the CD and $3\times$ the Hausdorff distance of \oursbase{}, and its 100 denoising steps make it 25$\times$ slower.
We verified that its training converged and that its sampler matches its training configuration.

\paragraph*{\textbf{Regression}}
\oursbase{} has a lower CD and a 27\% lower Hausdorff distance than TRTM, and it is the better of the two on 69\% and 80\% of the test frames, respectively.
TRTM keeps the lower vertex MSE, and the mean corner errors are close.
A regressor trained with a squared loss predicts the mean of the plausible states, which minimises the MSE but averages the self-occluded layers. \oursbase{} with a 1-step sampler is such a mean estimate and has a lower MSE than four steps as well, but a contracted cloth.
The median corner error of \oursbase{} is lower, but it more often swaps corner identities on the symmetric square. When corner identity is ignored, as it can be when a corner is selected for grasping, its corner error is 28\% lower than that of TRTM.
TRTM evaluates its network once per frame and \oursbase{} four times (9.6 vs.\ 29.4~ms); on the robot, both keep up with the camera (Sec.~\ref{ssec:realtime}).

\paragraph*{\textbf{Integration steps}}
One step gives a higher CD and a contracted cloth.
Four steps give the best CD, corner error and Hausdorff distance, and ten steps improve none of them at 2.5$\times$ the latency.
We use four steps throughout.

\subsection{Q2: Reconstructing Table-Top Folds}
\label{ssec:fold_results}
Accurate fold reconstruction is achieved primarily from the fold data. Our simulated folds close the gap for \ours{} and TRTM, but not for DPM (\autoref{tab:folds}). When trained on TRTM data alone, every method places the folded corners more than 100~mm from their true position. Fine-tuning \oursbase{} with the MuJoCo folds (+MJ) reduces the median error to 8.7~mm, with 94\% of the folded corners within 30~mm, at almost no cost on the TRTM test set (CD 2.47 vs.\ 2.46).

TRTM improves in the same way with the same samples (10.1~mm), whereas its control fine-tune without them does not (128~mm). The gain therefore comes from the simulated folds and not from the fine-tuning.
The two methods differ in the tail of the error, with 94\% of the folded corners of +MJ within 30~mm against 77\% for TRTM+MJ (90th percentile 23 vs.\ 73~mm).
TRTM+MJ is more accurate on single-corner folds (median 5.8 vs.\ 8.6~mm), and \oursbase{}+MJ on edge, double and imperfect folds, where more of the cloth is hidden (7.5 vs.\ 17.0~mm on edge folds).
DPM learns the folds only partially (median 44~mm).
The relief and the size-aware template, added for real cloth (Q3), cost about 1~mm on the folds (9.7~mm, still 94\% within 30~mm) and raise the CD on the TRTM test set from 2.47 to 2.56. \ours{} still has a lower CD and Hausdorff distance than TRTM and DPM (\autoref{tab:main_test}).


\begin{table}[t]
  \centering
  \footnotesize
  \caption{Real cloth, default setting: 40 rollouts, replayed offline with identical inputs. Mean over rollouts; $\pm$ over three training seeds (other rows: one model). CD in mm, IoU in \%, jitter in mm/frame$^2$, inference time in ms; FPS includes preprocessing. IoU$^\mathrm{LA}$: latency-aware replay on the moving frames. Best in \textbf{bold}.}
  \label{tab:real_world_exps}
  \setlength{\tabcolsep}{3pt}
  \begin{adjustbox}{max width=\linewidth}
  \begin{tabular}{l c c c c c c}
    \toprule
    \textbf{Method} & \textbf{CD}\,$\downarrow$ & \textbf{IoU}\,$\uparrow$ & \textbf{Jitter}\,$\downarrow$ & \textbf{ms}\,$\downarrow$ & \textbf{FPS}\,$\uparrow$ & \textbf{IoU$^\mathrm{LA}$}\,$\uparrow$ \\
    \midrule
    TRTM~\cite{wang2024trtm} & $14.0$ & $85.0$ & $\mathbf{22.8}$ & $\mathbf{17.6}$ & $\mathbf{19.6}$ & $75.5$ \\
    TRTM~\cite{wang2024trtm}+MJ & $12.1$ & $84.1$ & $33.0$ & $\mathbf{17.6}$ & $\mathbf{19.6}$ & $76.7$ \\
    \midrule
    DPM~\cite{tian2025uniclothdiff} & $10.0 \pm 1.4$ & $78.5 \pm 1.7$ & $82.0 \pm 4.5$ & $1215$ & $0.8$ & $72.7 \pm 0.8$ \\
    DPM~\cite{tian2025uniclothdiff}+MJ+R & $10.1$ & $74.6$ & $80.4$ & $1217$ & $0.8$ & $70.6$ \\
    \midrule
    \textsc{FlowCloth}-Base & $9.3 \pm 0.1$ & $91.3 \pm 0.2$ & $44.6 \pm 1.2$ & $44.9$ & $12.8$ & $88.6 \pm 0.3$ \\
    \textsc{FlowCloth} (ours) & $\mathbf{5.8 \pm 0.1}$ & $\mathbf{92.3 \pm 0.2}$ & $32.0 \pm 0.3$ & $45.1$ & $12.7$ & $\mathbf{89.1 \pm 0.4}$ \\
    \bottomrule
  \end{tabular}
  \end{adjustbox}
\end{table}

\begin{table}[t]
  \centering
  \footnotesize
  \caption{Real cloth, deployed setting. CD (mm) and jitter over all frames. False folds: share of the 720 flat still frames with a fold (in brackets: worst noise and training seed). Folded corners: median error of the 30 labelled corners (mm). Edge folds: shallow edge folds with the flap on the correct side. $\pm$ over three training seeds. Best in \textbf{bold}.}
  \label{tab:real_world_folds_main}
  \setlength{\tabcolsep}{3pt}
  \begin{adjustbox}{max width=\linewidth}
  \begin{tabular}{l c c c c c}
    \toprule
     & & & \textbf{False} & \textbf{Folded} & \textbf{Edge} \\
    \textbf{Method} & \textbf{CD}\,$\downarrow$ & \textbf{Jitter}\,$\downarrow$ & \textbf{folds (\%)}\,$\downarrow$ & \textbf{corners}\,$\downarrow$ & \textbf{folds (\%)}\,$\uparrow$ \\
    \midrule
    TRTM~\cite{wang2024trtm} & $14.2$ & $17.7$ & $3.5$ & $53.0$ & $0$ \\
    TRTM~\cite{wang2024trtm}+MJ & $12.3$ & $22.5$ & $26.8$ & $35.2$ & $\mathbf{96}$ \\
    \midrule
    \textsc{FlowCloth}-Base & $9.4 \pm 0.1$ & $20.3 \pm 0.3$ & $\mathbf{0.0}$ & $102.2 \pm 13.5$ & $0 \pm 0$ \\
    \quad +MJ & $\mathbf{5.3}$ & $26.3$ & $46.2\,(68.8)$ & $41.0$ & $53$ \\
    \quad +MJ+R & $5.5$ & $22.3$ & $21.0\,(26.0)$ & $25.3$ & $47$ \\
    \quad +MJ+R+T (ours) & $5.9 \pm 0.1$ & $\mathbf{15.6 \pm 0.1}$ & $\mathbf{0.0\,(0.8)}$ & $\mathbf{22.5 \pm 2.6}$ & $91 \pm 3$ \\
    \bottomrule
  \end{tabular}
  \end{adjustbox}
\end{table}

\subsection{Q3: Transfer to Real Cloth}
\label{ssec:real_results}
Fold data is necessary on real cloth, but it causes false folds on flat cloth; the relief and the size-aware template remove them. The resulting model fits the cloth more closely than both baselines on every rollout.

\paragraph*{\textbf{Baselines}}
\ours{} fits the observed surface with a CD of $5.8\pm0.1$~mm, against 12.1~mm for TRTM+MJ, which is fine-tuned with the same MuJoCo folds, and about 10~mm for both diffusion models (\autoref{tab:real_world_exps}).
Its CD is lower than that of TRTM+MJ on all 40 rollouts for each of its three seeds ($p<10^{-11}$), and lower than that of DPM+MJ+R on every rollout.
It also has the best outline, and the diffusion models the worst. 
Trained on the TRTM dataset alone, flow matching and diffusion fit the real surface about equally well. \oursbase{} has the lower CD on the three-seed means ($9.3\pm0.1$ vs.\ $10.0\pm1.4$~mm, $p<10^{-4}$), but two of the three DPM seeds are below it.
The outline separates the two on every seed and in every rollout, and DPM jitters almost twice as much.

\begin{table}[t]
  \centering
  \footnotesize
  \caption{Real rollouts, default setting, as \emph{robot}\,$|$\,\emph{manual}: 26 rollouts folded by the robot and 12 by a human. Mean over rollouts (3-seed mean). CD and contour error in mm, IoU in \%, time in ms. \textsc{FlowCloth}-C predicts only the 80 boundary nodes in \textit{a single step}, hence no surface metrics, and its jitter is that of the boundary.}
  \label{tab:real_world_manual_robot}
  \setlength{\tabcolsep}{3pt}
  \begin{adjustbox}{max width=\columnwidth}
  \begin{tabular}{l ccccc cc}
    \toprule
    \textbf{Method} & \textbf{CD\,$\downarrow$} & \textbf{IoU\,$\uparrow$} & \textbf{Contour\,$\downarrow$} & \textbf{Jitter\,$\downarrow$} & \textbf{Time\,$\downarrow$} & \textbf{FPS\,$\uparrow$} \\
    \midrule
    TRTM~\cite{wang2024trtm} & $14.0\,|\,14.6$ & $84.6\,|\,84.6$ & $31.2\,|\,31.5$ & $\mathbf{15.3}\,|\,\mathbf{41.8}$ & $17.6$ & $19.6$ \\
DPM~\cite{tian2025uniclothdiff} & $9.5\,|\,11.4$ & $77.9\,|\,79.1$ & $31.0\,|\,30.5$ & $78.9\,|\,96.0$ & $1215$ & $0.8$ \\
\midrule
\textsc{FlowCloth} & $\mathbf{5.3}\,|\,\mathbf{6.9}$ & $\mathbf{92.8}\,|\,\mathbf{90.7}$ & $\mathbf{22.3}\,|\,\mathbf{23.2}$ & $27.9\,|\,45.0$ & $45.1$ & $12.7$ \\
\textsc{FlowCloth}-C & -- & -- & $23.6\,|\,24.8$ & $33.9\,|\,55.3$ & $\mathbf{10.3}$ & $\mathbf{23.0}$ \\
    \bottomrule
  \end{tabular}
  \end{adjustbox}
\end{table}

\paragraph*{\textbf{Manual and robot rollouts}}
\autoref{tab:real_world_manual_robot} splits the rollouts by who manipulates the cloth.
The order of the methods is the same in both groups, and \ours{} has a lower CD than the released TRTM and than DPM on every robot and every manual rollout.
The CD and the jitter of every method are higher in the manual rollouts, where the cloth moves continuously.
In the default setting, the released TRTM is the steadiest method on the robot rollouts; on the manual ones its difference to \ours{} is not significant ($p=0.27$).

\paragraph*{\textbf{Contour-only variant}}
The fold planner needs only the cloth border and its corners.
\ours{}-C is trained with the same recipe, predicts only the contour (the \Nedge{} boundary nodes) and is sampled with a single Euler step.
On the MuJoCo test set its folded corners are 12.9~mm from the truth, against 9.7~mm for the same corners of \ours{} (\autoref{tab:folds}).
It needs about a quarter of the inference time of \ours{} and less than TRTM (10.3 vs.\ 45.1 and 17.6~ms), and runs at 23~FPS end-to-end (\autoref{tab:real_world_manual_robot}).
Most of this speed comes from the single step. The full mesh with one step is about as fast but contracts (Sec.~\ref{ssec:realtime}), whereas the outline error of \ours{}-C is 1.3~mm higher than that of the four-step full mesh (23.1 vs.\ 21.8~mm over all 40 rollouts, $p<10^{-6}$).
Its corner estimates are comparable in accuracy, both for the corners of the folded flap (median 27.6 vs.\ 25.6~mm, lower error on 13 of the 30 labelled corners, $p=0.09$) and the corners that lie flat on the table (15.3 vs.\ 14.4~mm, $p=0.25$).
\ours{}-C is thus the faster option when only the border is needed, as in the planner trials of Sec.~\ref{ssec:realtime}. The full mesh remains our main model because it also estimates the self-occluded layers.

\paragraph*{\textbf{Training components}}
\autoref{tab:real_world_folds_main} follows the training components in the deployed setting.
\oursbase{} does not find folds on real cloth. Its median error on the labelled folded corners is about 100~mm, and it reconstructs no shallow edge fold.
Fine-tuning with MuJoCo folds lowers the CD and the folded-corner error, but the model now predicts a folded-under strip in 46\% of the flat frames. TRTM shows the same effect.
The relief halves these false folds, and the size-aware template removes them. Their share is 0.0\% for each of the three seeds, and at most 0.8\%, six frames of one rollout, over all training and noise seeds.
The template also nearly doubles the share of correct shallow edge folds and lowers the jitter.
Together, the relief and the template cost some surface fit (CD 5.3 to 5.9~mm).

Against TRTM+MJ, \ours{} places the folded corners closer ($p=0.03$ on the three-seed means). It misses one of the 30 corners by more than 100~mm with each seed, and TRTM+MJ six.
TRTM+MJ reconstructs slightly more of the shallow edge folds, at the price of false folds in 27\% of the flat frames.
Folds of about a half are scored on the surface only, because the order of two layers of equal size cannot be verified from above.

\subsection{Q4: Real-Time Operation and Stability}
\label{ssec:realtime}
\ours{} keeps up with the recording, and in the deployed setting it is steadier than TRTM. The diffusion model cannot follow the moving cloth.

\paragraph*{\textbf{Latency}}
\ours{} needs 45~ms per frame and runs at 12.7~FPS end-to-end, against a median frame period of 159~ms in the recordings.
TRTM is faster, and so is the contour-only \ours{}-C, which runs at 23~FPS (Sec.~\ref{ssec:real_results}).
DPM needs 1.2~s per frame, so 7 to 8 frames pass before an estimate is ready.
In the latency-aware replay on the moving frames, \ours{} has the best outline, ahead of the slower DPM and of the faster TRTM+MJ.

\paragraph*{\textbf{Integration steps}}
With one Euler step, \ours{} runs at 22~FPS, but its CD rises from 5.8 to 6.8~mm, because the one-step estimate is contracted on real cloth as well.
Ten steps lower the CD by only 0.05~mm (5.76 vs.\ 5.81~mm) and raise the jitter (35.5 vs.\ 32.0), at 2.6$\times$ the inference time.

\paragraph*{\textbf{Temporal stability}}
In the default setting, \ours{} jitters more than the released TRTM and as much as TRTM+MJ.
Fixing the noise and stabilising the input each remove more than a fifth of the jitter (32.0 to 24.9 and 24.8), and both together halve it (to 15.6) at nearly the same accuracy.
In this deployed setting, \ours{} is steadier than both TRTM models, which receive the same input stabilisation ($p=0.025$ and $p<10^{-7}$; \autoref{tab:real_world_folds_main}).
A warm start lowers the jitter further, to 12.0.

\begin{table}[t]
  \centering
  \footnotesize
  \caption{Folding towards a goal with the CloSE planner: 20 robot trials on three cloths and four goals (Fig.~\ref{fig:planner_goals}). Grasp: grasp success rate, trials in which the gripper picks up a corner of the cloth. Place: placement success rate, trials in which the silhouette IoU with the goal after the fold is at least 0.9. IoU: silhouette IoU with the goal (\%) after a rigid alignment in the image, before $\rightarrow$ after the fold, mean over the trials. \ours{}: the full-mesh main method; \ours{}-C: contour-only variant.}
  \label{tab:real_world_planner}
  \setlength{\tabcolsep}{3pt}
  \begin{adjustbox}{max width=\columnwidth}
  \begin{tabular}{l ccc ccc}
    \toprule
    & \multicolumn{3}{c}{\ours{}} & \multicolumn{3}{c}{\ours{}-C} \\
    \cmidrule(lr){2-4}\cmidrule(lr){5-7}
    \textbf{Goal} & \textbf{Grasp} & \textbf{Place} & \textbf{IoU (\%)\,$\uparrow$} & \textbf{Grasp} & \textbf{Place} & \textbf{IoU (\%)\,$\uparrow$} \\
    \midrule
    diagonal & $3/3$ & $3/3$ & $58 \rightarrow 96$ & $3/3$ & $3/3$ & $58 \rightarrow 95$ \\
    diagonal, rotated & $3/3$ & $2/3$ & $70 \rightarrow 91$ & $2/2$ & $0/2$ & $72 \rightarrow 85$ \\
    single corner & $2/2$ & $2/2$ & $76 \rightarrow 94$ & $2/2$ & $2/2$ & $79 \rightarrow 96$ \\
    deeper corner fold & $2/2$ & $2/2$ & $75 \rightarrow 96$ & $3/3$ & $3/3$ & $82 \rightarrow 96$ \\
    \midrule
    All & $10/10$ & $9/10$ & $68 \rightarrow 94$ & $10/10$ & $8/10$ & $72 \rightarrow 93$ \\
    \bottomrule
  \end{tabular}
  \end{adjustbox}
\end{table}
\paragraph*{\textbf{Folding with CloSE}}
\autoref{tab:real_world_planner} reports the 20 trials.
The grasp success rate is 100\% (20/20 trials), with the full mesh and the contour-only variant.
The placement success rate is 90\% with the full mesh and 80\% with the contour, and the fold raises the IoU with the goal from 68\% to 94\% and from 72\% to 93\% on average; the two estimators cannot be told apart on the final IoU ($p=0.97$, Mann--Whitney U test).
The three failed placements are rotated diagonal folds, which end at an IoU of 84\% to 88\%; the other three goals succeed in all trials with both estimators.

\section{Conclusion}
\label{sec:conclusion}
We presented \ours{}, a few-step conditional flow-matching method for real-time cloth state estimation.
It is more accurate than a 100-step diffusion model with the same architecture and 25$\times$ faster, and on the TRTM test set it attains a lower Chamfer and Hausdorff distance than the GNN released with that dataset.
Simulated table-top folds, which complement the TRTM dataset, let both \ours{} and TRTM reconstruct folded corners. On real cloth, these folds also cause false folds on flat cloth, which an observation relief and a size-aware template remove.
On 40 real rollouts of four cloths, the resulting model fits the observed cloth more closely than  TRTM and the diffusion model trained with the same folds (CD 5.8 vs.\ 12.1 and 10.1~mm) at 12.7~FPS and, with fixed sampling noise and stabilised inputs, is steadier than both TRTM baselines. With the CloSE planner, the robot grasped a corner in all 20 trials and reached the goal in 9 of 10 trials with the full mesh and 8 of 10 with the contour-only variant, which runs at 23 FPS.

Several limitations remain.
The method needs the two side lengths of the cloth, which we measure in one flat view.
The evidence on folded corners rests on 30 labelled corners, and folds of about a half cannot be verified from a single top view.
Trained on the TRTM dataset alone, flow matching and diffusion fit the real surface about equally well; the advantage of flow matching there lies in the outline, the jitter and the speed.
Future work will add fold data that covers these cases and use the estimates in a model-predictive folding controller.




\bibliographystyle{ieeetr}
\bibliography{example}  

\end{document}